\documentclass[10pt,letterpaper]{article}
\usepackage{arxiv/techreport}
\usepackage{placeins}
\newcommand{\avgstat}[2]{\mbox{#1\,{\scriptsize$\pm$#2}}}
\newcommand{\avgstatbest}[2]{\mbox{\textbf{#1}\,{\scriptsize$\pm$#2}}}
\newcommand{\maketitlesupplementary}{%
  \begin{center}
    {\fontsize{17}{21}\selectfont\bfseries\sffamily Supplementary Material\par}
  \end{center}
  \vspace{0.5em}%
  \suppressfloats[t]}

\usepackage[pagebackref,breaklinks,colorlinks,allcolors=reportblue]{hyperref}
\hypersetup{pdftitle={Visual Memory as Evidence: Persistent Task-State Reasoning in World\textendash Action Models}}
\title{Visual Memory as Evidence: Persistent\\Task-State Reasoning in World--Action Models}
\makeatletter
\teamlogo{%
  \ifdefined\Gread@transgroupfalse
    \let\Gread@transgrouptrue\Gread@transgroupfalse
  \fi
  \includegraphics[height=1.05cm]{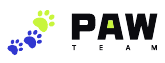}}
\makeatother
\hypersetup{pdfauthor={Junjie Gao, Zixuan Zhang, Zhonghua Wu, Siyuan Song, Zengrong Lin, Jiaxin Liu, Qingyi Tao, Yicheng Wu, Wen Nuan, Chen Change Loy, Mir Feroskhan}}
\author{%
  Junjie~Gao\aff{1*},
  Zixuan~Zhang\aff{1*},
  Zhonghua~Wu\aff{2*\textdagger},
  Siyuan~Song\aff{1},
  Zengrong~Lin\aff{3},
  Jiaxin~Liu\aff{1},\\
  Qingyi~Tao\aff{2},
  Yicheng~Wu\aff{4},
  Wen~Nuan\aff{1},
  Chen~Change~Loy\aff{5,6},
  Mir~Feroskhan\aff{1}}
\affiliations{%
  \aff{1}Nanyang Technological University,\enspace
  \aff{2}SenseTime Research, Singapore,\\
  \aff{3}Tongji University,\enspace
  \aff{4}Imperial College London,\\
  \aff{5}S-Lab, Nanyang Technological University,\enspace
  \aff{6}ACE Robotics}
\authornotes{\aff{*}Equal contribution,\enspace \aff{\textdagger}Project lead}

\begin{document}
\begin{titlecard}
\begin{abstract}
Video-pretrained World--Action Models (WAMs) leverage learned
visual dynamics for robotic control, while recent
memory-augmented approaches extend their access to
interaction history through visual memory. However,
preserving historical observations does not explicitly
ensure the persistent maintenance and updating of
instruction-relevant task states. 
Historical observations provide evidence of what happened, but subsequent actions
depend on what that evidence implies for the evolving
task state.
This motivates integrating new evidence with
previously maintained task information across successive
control requests. 
To this end, we propose
\textbf{State-WAM}, which complements visual memory with a
\textbf{Recurrent State Reasoner (RSR)} for persistent
task-state reasoning. State-WAM retains a sampling-based visual KV cache while extracting instruction-grounded evidence from history-conditioned Video DiT features. Guided by structured task-state supervision, recurrent states integrate this evidence across interactions and modulate the Action DiT, complementing visual history with persistent task-state information for action generation. 
On RoboMME, State-WAM achieves \textbf{53.75\%} overall success, outperforming the strongest WAM baseline RTP (48.63\%). Removing the recurrent task-state pathway reduces success to 41.58\%, demonstrating its benefit beyond visual memory alone. 
It further achieves a mean success rate of \textbf{61.7\%} across four real-world tasks, demonstrating superior performance in practical robotic manipulation.
\end{abstract}
\end{titlecard}

\suppressfloats[t]
\section{Introduction}
\label{sec:intro}

Video-pretrained world–action models (WAMs) offer a promising foundation for robotic manipulation by coupling learned visual dynamics with action generation. However, long-horizon manipulation requires decisions that depend not only on the current observation but also on information accumulated throughout past interactions. Such tasks require two complementary forms of information: historical visual evidence that preserves what has been observed, and evolving task states that capture what this evidence implies for subsequent actions. Crucially, task-relevant information must persist when the corresponding visual evidence is no longer observable and be updated as new interactions unfold.

\begin{figure}[t]
  \centering
  \captionsetup{skip=6pt}
  \newcommand{\wampanel}[4]{%
    \begin{tikzpicture}
      \path[use as bounding box] (0,0) rectangle (#1,#2);
      \clip #3;
      \node[inner sep=0pt,outer sep=0pt] at (0.5*#1,0.5*#2)
        {\includegraphics[viewport=#4,clip,width=#1]{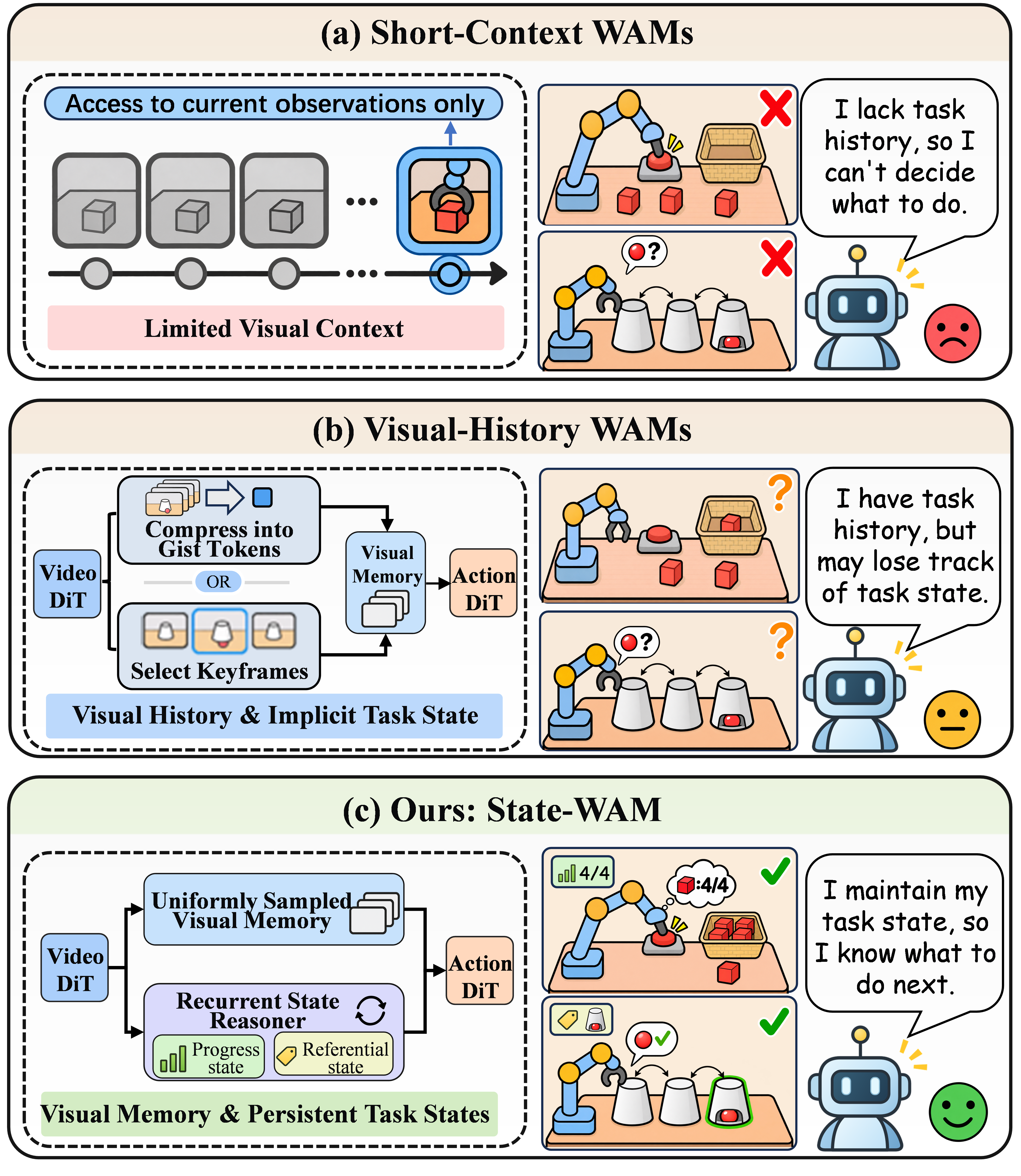}};
    \end{tikzpicture}}
  \newcommand{\wamcolumn}[3]{%
    \begin{minipage}[t]{0.321\linewidth}
      \centering
      {\sffamily\bfseries #1\par}
      \vspace{4pt}
      \wampanel{147pt}{88pt}
        {(0,5pt) -- (5pt,0) -- (147pt,0) -- (147pt,88pt) -- (0,88pt) -- cycle}
        {#2}\par
      \vspace{2pt}
      \wampanel{136pt}{90pt}
        {(0,0) -- (127pt,0) -- (136pt,9pt) -- (136pt,90pt) -- (0,90pt) -- cycle}
        {#3}%
    \end{minipage}}
  \wamcolumn{(a) Short-Context WAMs}
    {44.4 1844.4 1216.8 2538}{1224 1839 2299.8 2531.4}\hfill
  \wamcolumn{(b) Visual-History WAMs}
    {44.4 970.2 1216.8 1644.6}{1227 968.4 2302.8 1642.2}\hfill
  \wamcolumn{(c) Ours: State-WAM}
    {44.4 55.2 1216.8 755.4}{1233 53.4 2308.8 764.4}
  \caption{\textbf{Motivation for State-WAM:} Complementing visual memory with persistent task-state reasoning.
    \textbf{(a)} Short-context WAMs rely on current observations, limiting access to task-relevant history.
    \textbf{(b)} Visual-history WAMs retain past observations through compression or keyframe selection, but access to history alone does not ensure consistent task-state tracking.
    \textbf{(c)} State-WAM combines visual memory with a recurrent state reasoner to maintain persistent progress and referential states for action generation.}
  \label{fig:concept}
\end{figure}

Recent memory-augmented WAMs have explored different approaches to history-dependent manipulation. MemoryWAM~\cite{yang2026memorywam} organizes historical visual evidence through anchor frames, recent observations, and compressed gist tokens, while Long-WAM~\cite{huang2026longwam} investigates the role of extended visual context and video pretraining. Beyond visual history management, DiM-WAM~\cite{wang2026dimwam} introduces event-oriented memory banks with progress supervision, HiMem-WAM~\cite{sun2026himemwam} employs hierarchical skill representations and boundary-triggered memory updates, and CogWAM~\cite{wang2026cogwam} maintains an explicit semantic state across interactions. 
While these approaches advance historical context utilization and task-aware memory modeling, task-relevant information can evolve within an unchanged skill or subtask, requiring continued integration of new evidence across successive control requests. This raises an important question: how can WAMs build upon history-conditioned visual representations to maintain persistent task states that guide subsequent action generation?

\begingroup
\setlength{\parskip}{0.3em}
Addressing this challenge requires interpreting new visual evidence in light of the instruction and previously accumulated task information. The task-level implications of new evidence may involve advancing task progress, revising object associations, or preserving previously established information. We refer to this instruction-grounded process of inferring, maintaining, and revising task-relevant information as persistent task-state reasoning. This motivates a recurrent state pathway that complements visual memory, enabling task information to persist and evolve across interactions while retaining access to visual history for action generation.

To realize this design, we introduce \textbf{State-WAM}, which augments a video-pretrained WAM with a \textbf{Recurrent State Reasoner (RSR)} while retaining its sampling-based visual KV cache. 
At each action request, an instruction-grounded Evidence Reader extracts task-relevant evidence from intermediate Video DiT features conditioned on current observations and visual history.
RSR then integrates this evidence with previously maintained states through separate recurrent branches, capturing complementary aspects of task progression and referential context. Structured auxiliary supervision guides the recurrent states toward task-relevant information, while the action objective jointly shapes them for control. Finally, a lightweight State Modulator incorporates the updated states into the Action DiT through adaptive normalization, allowing persistent task information to guide action generation alongside the original visual conditioning.

We evaluate State-WAM on RoboMME~\cite{dai2026robomme},
comprising 16 history-dependent manipulation tasks
across four suites, and on four real-world manipulation
tasks.
On RoboMME, State-WAM achieves 53.75\% overall success,
outperforming RTP~\cite{liu2026rtp}, the strongest
WAM baseline in our comparison (48.63\%).
It also outperforms the visual-memory WAM baseline
(41.58\%) across all four task suites.
Ablations further show that removing structured
supervision or temporal recurrence reduces success
to 42.00\% and 45.38\%, respectively, highlighting
the importance of both learning task-relevant states
and maintaining them across interactions.
On four real-world tasks, State-WAM achieves 61.7\%
mean success, compared with 43.3\% for
FrameSamp+Modul~\cite{dai2026robomme} and 18.3\%
for $\pi_{0.5}$~\cite{intelligence2025pi_}.

In summary, our contributions are threefold:
\begin{itemize}[nosep]
  \item We propose \textbf{State-WAM}, which complements the visual memory of WAMs with persistent task-state reasoning, maintaining evolving task states across control requests.
  \item We develop a Recurrent State Reasoner (RSR)
comprising an instruction-grounded Evidence Reader
and a Recurrent State Updater, guided by structured
task-state supervision.
A lightweight State Modulator further incorporates
the maintained progress and referential states into
the Action DiT for action generation.
\item State-WAM achieves 53.75\% overall success on RoboMME and demonstrates real-world effectiveness with 61.7\% mean success across four manipulation tasks.
\end{itemize}
\endgroup

\section{Related Work}
\label{sec:related_work}

\begin{figure*}[t]
  \centering
  \includegraphics[width=\textwidth]{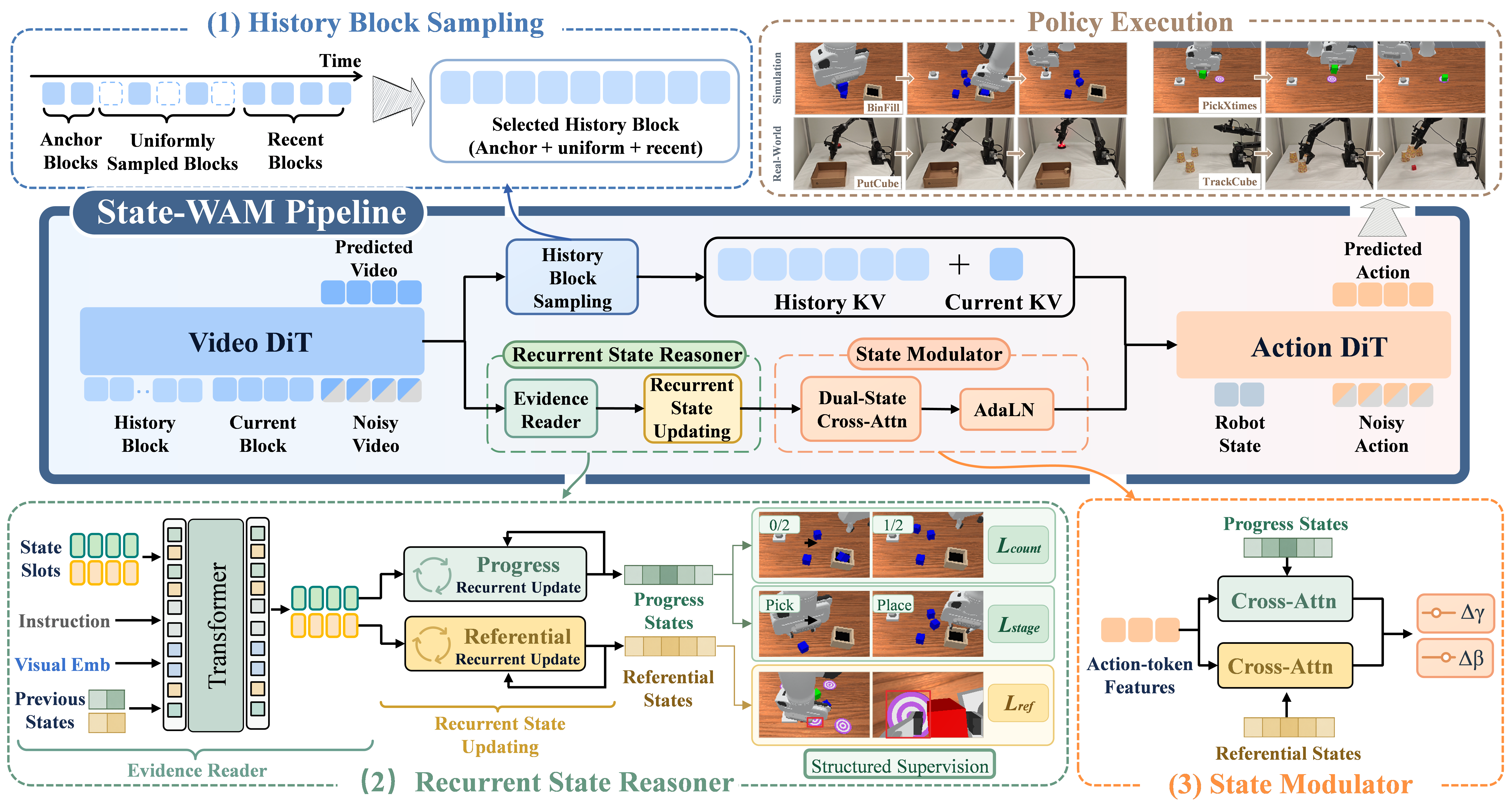}
\caption{Overview of State-WAM.
(1) History block sampling combines anchor, uniformly sampled, and recent observations to preserve long-range visual context.
(2) An instruction-grounded evidence reader and two recurrent branches maintain task-progress and referential states, with auxiliary supervision for task progress estimation and referential grounding.
(3) The State Modulator integrates progress and
referential states into the Action DiT through AdaLN, while preserving
visual KV attention and proprioceptive inputs.
}
  \label{fig:framework}
\end{figure*}

\noindent\textbf{Video-Pretrained World--Action Models.}
Video-pretrained WAMs leverage generative video learning
to support robotic control. GR-2 models
video and actions, while Cosmos Policy, DreamZero, and
LingBot-VA extend video-generative modeling to robot
policies~\cite{cheang2024gr2,
kim2026cosmospolicy,ye2026dreamzero,li2026lingbotva}.
DiT4DiT exploits intermediate video diffusion features
for action prediction, while Fast-WAM leverages video
co-training without requiring future-video generation
at inference~\cite{ma2026dit4dit,yuan2026fastwam}.
ST-WAM combines semantic and generative representations
for robust manipulation~\cite{wang2026stwam}.
For longer-horizon control, Long-WAM investigates extended
visual context, while RTP maintains revisable visual
plans~\cite{huang2026longwam,liu2026rtp}.
These advances provide the foundation for exploiting
video-pretrained representations in action generation.
State-WAM builds on Fast-WAM and uses its intermediate Video DiT features as evidence to update persistent task states across control requests.

\noindent\textbf{Memory and Task-State Modeling.}
Memory-augmented policies employ different mechanisms
to preserve and utilize interaction history.
Within WAMs, MemoryWAM combines historical anchors,
recent observations, and compressed gist tokens,
while RM-WAM selectively utilizes visual and event
memories~\cite{yang2026memorywam,miao2026rmwam}.
DiM-WAM introduces event-oriented memory with progress
supervision, HiMem-WAM updates memory at predicted skill boundaries,
and CogWAM maintains an explicit semantic state through
event-triggered updates to guide world prediction
and action generation~\cite{wang2026dimwam,sun2026himemwam,wang2026cogwam}.
Beyond WAMs, MemoryVLA organizes perceptual and cognitive
memory, while ReMem-VLA and ReCAT explore recurrent
memory mechanisms for history-dependent control
~\cite{shi2026memoryvla,li2026rememvla,vanjani2026recat}.
Mem4Act and IMPRINT learn task-relevant latent memories
with auxiliary supervision, whereas MOST explicitly
supervises subtask progress and object states
~\cite{zhang2026mem4act,wu2026memory,he2026most}.
Building on these advances, State-WAM retains
historical visual evidence while recurrently
maintaining instruction-relevant task states
for direct action conditioning.

\section{Method}
\label{sec:method}

We introduce \textbf{State-WAM}, a video-pretrained world–action model that complements visual memory with persistent task-state reasoning. As illustrated in Fig.~\ref{fig:framework}, State-WAM retains a sampled visual KV cache to provide historical visual context, while a Recurrent State Reasoner (RSR) interprets instruction-relevant evidence and integrates it with previously maintained task states across interactions. The recurrent states capture complementary aspects of task progression and referential context, guided by structured supervision. A lightweight State Modulator incorporates these updated states into the Action DiT, allowing persistent task information to guide action generation alongside the original visual conditioning.

Our backbone follows the Mixture of Transformers (MoT)
architecture of Fast-WAM~\cite{yuan2026fastwam},
comprising a Video DiT and an Action DiT.
At each control request $t$, the robot receives front-view
and wrist-view images $\mathbf{o}_t$, proprioception
$\mathbf{p}_t$, and an instruction $\ell$.
Under a fixed context budget, we construct a visual
memory $\mathcal{M}_t^v$ from early anchor blocks,
uniformly sampled historical blocks, and recent
observation blocks.
The Action DiT continues to attend to their cached
video keys and values, preserving access to historical
visual evidence for action generation.
Meanwhile, RSR reads the value features of current
clean-observation tokens at an intermediate Video DiT
layer $l_e$.
Having attended to the sampled history in preceding
layers, these features provide current visual evidence
conditioned on historical context for recurrent
state updating.
During inference, RSR updates its states once per
control request, keeping them fixed throughout
action denoising.

\subsection{Recurrent State Reasoner}
\label{sec:method_rsr}
Although Video DiT provides history-conditioned features
at each control request, these features do not establish
an explicit state transition across requests.
RSR introduces this temporal continuity by conditioning
both evidence extraction and recurrent updating on
previously maintained task states.
Specifically, RSR comprises an instruction-grounded
Evidence Reader built from multi-head attention layers
and a Recurrent State Updater with two GRUs.
The reader extracts task-relevant evidence conditioned
on the instruction and previous states, while the
updater integrates this evidence into persistent
task representations.
We represent the recurrent states as
$\mathbf{H}_t=\{\mathbf{h}_{t,i}\}_{i=1}^{K}$,
where $\mathbf{h}_{t,i}\in\mathbb{R}^{d}$.
These states are organized into progress and referential
groups, with four slots per group.

\noindent\textbf{Instruction-grounded evidence reading.}
Let $\mathbf{L}$ denote the instruction-token embeddings.
We obtain the current two-camera spatial features
$\mathbf{F}_t$ by projecting the value features of current
clean-observation tokens from Video DiT layer $l_e$,
augmented with spatial, camera, and temporal encodings.
These features have incorporated historical visual
context through preceding Video DiT layers, providing
the basis for task-relevant evidence extraction.
For each state slot, the Evidence Reader initializes
a query from a learned slot embedding and its previous
hidden state.
The queries first attend to the previous state set
and instruction tokens before retrieving visual evidence
from $\mathbf{F}_t$.
This allows evidence selection to reflect both the
instruction and previously accumulated task information,
rather than relying on visual features alone.
A shared output projection combines each query with
its visual readout and auxiliary input $m_t$ to produce
the evidence embeddings:
\begin{equation}
    \mathbf{E}_t =
    R_\phi(\mathbf{H}_{t-1},\mathbf{L},
    \mathbf{F}_t,m_t),
    \label{eq:rsr_evidence}
\end{equation}
where $\mathbf{E}_t=\{\mathbf{e}_{t,i}\}_{i=1}^{K}$
contains one embedding per state slot, and $m_t$
encodes the observation interval and the
demonstration/execution phase.
The reader shares its attention and projection parameters
across state types, while slot-specific queries
retrieve different aspects of task-relevant evidence.

\noindent\textbf{Recurrent state updating.}
The extracted evidence provides task-relevant information
at the current control request, which must be integrated
with previously maintained states to preserve and revise
task information across interactions.
We update each state slot using a gated recurrent unit
(GRU)~\cite{cho2014learning}:
\begin{equation}
    \mathbf{h}_{t,i}
    = \operatorname{GRU}_{\tau_i}
    (\mathbf{e}_{t,i}, \mathbf{h}_{t-1,i}),
    \qquad \tau_i \in \{\mathrm{prog},\mathrm{ref}\},
    \label{eq:rsr_state_update}
\end{equation}
where $\tau_i$ denotes the state type.
The gated update allows accumulated information to be
retained or revised according to incoming evidence.
We use separate GRU parameters for progress and
referential states, allowing the two groups to learn
different temporal update dynamics, while sharing
parameters among slots of the same type.
All hidden states are initialized to zero at episode
boundaries and updated at each control request.
Structured supervision (Sec.~\ref{sec:method_training}) guides the recurrent
states toward task-relevant information, while the
updated states are further used for action conditioning
through the State Modulator (Sec.~\ref{sec:method_modulation}).

\subsection{State Modulator}
\label{sec:method_modulation}

The recurrent states capture task information accumulated
across control requests, but simply providing these states
as additional context does not explicitly determine how
they should influence action representations.
We therefore introduce a lightweight State Modulator
that directly conditions the Action DiT through
state-dependent adaptive layer normalization (AdaLN),
while preserving its original visual conditioning.
At Action DiT layer $l$, let $\mathbf{A}_t^{(l)}$
denote the action-token features before the feed-forward
network (FFN), and $\mathbf{H}_t^\tau$ the updated
states of type $\tau\in\{\mathrm{prog},\mathrm{ref}\}$.
Two independent cross-attention branches use action
features as queries to read the corresponding state
groups, producing token-wise scale and shift offsets:
\begin{equation}
\begin{aligned}
\mathbf{R}_t^{(l,\tau)}
&=\operatorname{CrossAttn}_{\tau}^{(l)}
\left(\mathbf{A}_t^{(l)},\mathbf{H}_t^\tau\right),\\
(\Delta\boldsymbol{\gamma}_t^{(l)},
 \Delta\boldsymbol{\beta}_t^{(l)})
&=\sum_{\tau}
\operatorname{MLP}_{\tau}^{(l)}
\left(\mathbf{R}_t^{(l,\tau)}\right).
\end{aligned}
\label{eq:rsr_state_modulator}
\end{equation}
This action-dependent readout allows individual action
tokens to access different aspects of the maintained
task states, while layer-specific parameters adapt
the modulation to different action representations.

We incorporate the state-dependent offsets into the
original FFN AdaLN parameters, $\boldsymbol{\gamma}^{(l)}$
and $\boldsymbol{\beta}^{(l)}$, which are conditioned on
the denoising timestep.
The modulated FFN input is given by
\begin{equation}
\begin{aligned}
\tilde{\mathbf{A}}_t^{(l)}
={}&
\left(
1+\boldsymbol{\gamma}^{(l)}
+\Delta\boldsymbol{\gamma}_t^{(l)}
\right)
\odot
\operatorname{LN}\left(\mathbf{A}_t^{(l)}\right)\\
&+\boldsymbol{\beta}^{(l)}
+\Delta\boldsymbol{\beta}_t^{(l)}.
\end{aligned}
\label{eq:rsr_adaln}
\end{equation}
Here, $\operatorname{LN}$ denotes layer normalization
and $\odot$ denotes element-wise multiplication.
We zero-initialize the final output projections so
that the state-dependent offsets initially vanish,
preserving the pretrained Action DiT computation
at initialization.
During action denoising, the recurrent states remain
fixed, while the modulation offsets adapt to the
evolving action-token features.

\subsection{Task-State Supervision and Training}
\label{sec:method_training}

While action prediction gradients propagate to RSR
through the State Modulator, they do not explicitly
constrain what task information the recurrent states
should retain or how it should evolve.
We therefore introduce structured auxiliary supervision,
in addition to the action objective, to guide the
recurrent states toward two complementary aspects
of task information: task progression and referential
context.
These auxiliary losses are jointly optimized with
the action objective, encouraging task-relevant
state representations that support action generation.

\noindent\textbf{Progress supervision.}
Task progression involves not only accumulated event
completion but also transitions between operations and
the current semantic execution stage.
We therefore supervise the updated progress states
$\mathbf{H}_t^{\mathrm{prog}}$ using three complementary
objectives.
An instruction-conditioned attention readout aggregates
the progress states into a task-relevant representation,
from which a classifier predicts the accumulated event
count.
An MLP further predicts the count increment from the
concatenated previous and current readouts, providing
supervision for changes across control requests.
To capture progression beyond event counting, an
additional stage readout from
$\mathbf{H}_t^{\mathrm{prog}}$ predicts the current
semantic operation stage.
The combined progress loss is
\begin{equation}
\mathcal{L}_{\mathrm{prog}}
=
\mathcal{L}_{\mathrm{count}}
+\lambda_{\Delta}\mathcal{L}_{\Delta}
+\lambda_{\mathrm{stage}}\mathcal{L}_{\mathrm{stage}}.
\label{eq:rsr_progress_loss}
\end{equation}
Each objective is applied only where its corresponding
annotations are valid.
Together, these objectives encourage the recurrent states to capture both event-level progress and semantic execution stages across interactions.

\noindent\textbf{Referential supervision.}
To associate previously maintained referential information
with the current visual scene, we supervise the updated
referential states through instruction-conditioned target
grounding.
An attention readout conditioned on the instruction
embeddings $\mathbf{L}$ aggregates
$\mathbf{H}_t^{\mathrm{ref}}$ into target representations.
A grounding head then attends to the current spatial
features $\mathbf{F}_t$ to predict target visibility
and bounding boxes in both camera views.
The referential loss combines visibility classification
with spatial localization:
\begin{equation}
\begin{aligned}
\mathcal{L}_{\mathrm{ref}}
={}&\lambda_{\mathrm{vis}}\mathcal{L}_{\mathrm{BCE}}
+\lambda_{\mathrm{box}}\mathcal{L}_{1}
+\lambda_{\mathrm{giou}}\mathcal{L}_{\mathrm{GIoU}}.
\end{aligned}
\label{eq:rsr_referential_loss}
\end{equation}
Bounding-box losses are applied only to visible targets
with valid annotations.
This objective encourages the recurrent states to
preserve instruction-relevant referential information
that supports target grounding as the scene evolves.

\noindent\textbf{Training strategy.}
We adopt a two-stage training strategy, first establishing
video--action representations and then jointly optimizing
recurrent task-state reasoning and action generation.
In the first stage, we train the WAM backbone, including
the Video DiT, Action DiT, and proprioceptive encoder,
using video and action flow-matching objectives:
\begin{equation}
\mathcal{L}_{\mathrm{WAM}}
=\mathcal{L}_{\mathrm{video}}
+\mathcal{L}_{\mathrm{action}}.
\label{eq:wam_pretraining_loss}
\end{equation}
In the second stage, we jointly optimize the WAM backbone,
RSR, State Modulator, and auxiliary prediction heads:
\begin{equation}
\mathcal{L}
=\mathcal{L}_{\mathrm{WAM}}
+\lambda_p\mathcal{L}_{\mathrm{prog}}
+\lambda_r\mathcal{L}_{\mathrm{ref}}.
\label{eq:rsr_total_loss}
\end{equation}
The action objective optimizes the recurrent states
through the State Modulator across all tasks, while
structured supervision guides their progression and
referential representations where valid annotations
are available.
The pretrained VAE and text encoder remain frozen
throughout both stages.

\noindent\textbf{Recurrent training.}
To preserve historical state continuity during training
while limiting computational cost, we adopt full-history
burn-in with truncated backpropagation through time
(TBPTT).
Before each training window, all preceding recurrent
updates within the same episode are replayed
without gradient tracking to reconstruct the
recurrent states.
Gradients are then propagated through up to four
consecutive control requests.
This allows training to use accumulated task states
consistent with episode-level recurrence at inference,
without backpropagating through the entire history.
\section{Experiments}
\label{sec:experiments}

\subsection{Experimental Setup}
\label{sec:exp_setup}

\noindent\textbf{Simulation benchmark.}
We evaluate State-WAM on RoboMME~\cite{dai2026robomme},
a benchmark comprising 16 history-dependent manipulation
tasks across four suites: Counting, Permanence, Reference,
and Imitation.
These suites evaluate event counting, object permanence
under occlusion and scene changes, recall of previously
specified targets, and reproduction of demonstrated
behaviors, respectively.
We use the official training split with 100 demonstrations
per task and evaluate on 50 held-out test episodes per task.
For each checkpoint, we repeat evaluation using three
inference noise seeds (0, 1, and 2), while keeping the
test episodes fixed.
We report mean success rates with standard deviations
across these evaluations.

\noindent\textbf{Implementation details.}
We instantiate RSR with four progress and four
referential state slots, each with a 256-dimensional
hidden state, updated by separate GRUs.
The Evidence Reader extracts clean-observation value
features before Video DiT block 16, while the State
Modulator applies additive scale and shift offsets
to the Action DiT FFN AdaLN.
Front-view and wrist-view images are resized to
$224\times224$, and the visual KV cache retains
anchor, uniformly sampled, and recent observation
blocks under a fixed context budget.
At inference, recurrent states are reset at episode
boundaries and updated once per 16-step action chunk,
remaining fixed across 10 denoising steps.
We train for 80k optimization steps using a two-stage
strategy: 40k steps of WAM training with a peak learning
rate of $10^{-4}$, followed by 40k steps of joint
training with learning rates of $3\times10^{-5}$
for both DiT experts and the Evidence Reader, and
$10^{-4}$ for the remaining RSR components and
State Modulator.
Training uses eight NVIDIA A800 GPUs with an effective
batch size of 32.

\begin{table*}[htbp]
  \centering
  \caption{
    Success rates (\%) on RoboMME across four task suites.
    Paradigm distinguishes VLA and WAM policies.
    Overall is the unweighted mean across the four suites.
    Fast-WAM and State-WAM are reported as mean
    $\pm$ standard deviation over three inference noise seeds.
    \textbf{Bold} indicates the highest mean in each column.
  }
  \label{tab:robomme_main}
  \small
  \setlength{\tabcolsep}{3pt}
  \renewcommand{\arraystretch}{1.10}

  \begin{tabular*}{\textwidth}{
    @{\extracolsep{\fill}}lcccccc@{}
  }
    \toprule
    \textbf{Method}
      & \textbf{Paradigm}
      & \textbf{Imitation}
      & \textbf{Permanence}
      & \textbf{Reference}
      & \textbf{Counting}
      & \textbf{Overall} \\
    \midrule

    $\pi_{0.5}$~\cite{intelligence2025pi_,dai2026robomme}
      & VLA
      & 8.78 & 17.00 & 17.17 & 28.78 & 17.93 \\

    TokenDrop + Modul~\cite{dai2026robomme}
      & VLA
      & 38.28 & 26.83 & 34.72 & 52.33 & 38.04 \\

    FrameSamp + Modul~\cite{dai2026robomme}
      & VLA
      & 51.39 & 25.11 & 36.33 & 65.22 & 44.51 \\

    LaST$_0$~\cite{liu2026last0,shi2026flowmem}
      & VLA
      & 49.00 & 28.00 & 36.50 & 71.50 & 46.25 \\

    FlowMem~\cite{shi2026flowmem}
      & VLA
      & 50.50 & 29.00 & 37.50
      & \textbf{75.00} & 48.00 \\

    Mem4Act~\cite{zhang2026mem4act}
      & VLA
      & 56.00 & 31.50 & 39.50 & 72.50 & 49.88 \\

    \midrule

    Fast-WAM~\cite{yuan2026fastwam}
      & WAM
      & 10.83\,{\scriptsize$\pm 2.25$}
      & 10.50\,{\scriptsize$\pm 1.32$}
      & 5.67\,{\scriptsize$\pm 1.26$}
      & 13.17\,{\scriptsize$\pm 1.04$}
      & 10.04\,{\scriptsize$\pm 0.51$} \\

    LingBot-VA (time-aware)~\cite{li2026lingbotva,liu2026rtp}
      & WAM
      & 54.50 & 42.50 & 37.00 & 27.50 & 40.38 \\

    RTP~\cite{liu2026rtp}
      & WAM
      & 62.00 & 51.50
      & \textbf{47.50}
      & 33.50 & 48.63 \\

    \textbf{State-WAM (Ours)}
      & WAM
      & \textbf{68.50}\,{\scriptsize$\pm 1.00$}
      & \textbf{57.50}\,{\scriptsize$\pm 0.87$}
      & 39.33\,{\scriptsize$\pm 0.76$}
      & 49.67\,{\scriptsize$\pm 0.76$}
      & \textbf{53.75}\,{\scriptsize$\pm 0.45$} \\

    \bottomrule
  \end{tabular*}
\end{table*}

\noindent\textbf{Baselines.}
We compare State-WAM with representative VLA and WAM
methods on RoboMME, focusing on policies without a
separate high-level reasoning model at inference.
The VLA baselines include $\pi_{0.5}$~\cite{intelligence2025pi_} and its
visual-memory variants, TokenDrop+Modul and
FrameSamp+Modul~\cite{dai2026robomme},
LaST$_0$~\cite{liu2026last0,shi2026flowmem},
FlowMem~\cite{shi2026flowmem}, and
Mem4Act~\cite{zhang2026mem4act}.
The WAM baselines include
Fast-WAM~\cite{yuan2026fastwam},
LingBot-VA~\cite{li2026lingbotva,liu2026rtp},
and RTP~\cite{liu2026rtp}.
We train Fast-WAM and evaluate a fixed checkpoint
using three inference noise seeds.
For LingBot-VA, we use the time-aware variant
reported in RTP, with suite-level scores aggregated
from its per-task results.

\subsection{Main Results}
\label{sec:main_results}

\noindent\textbf{Overall performance.}
Table~\ref{tab:robomme_main} compares State-WAM with
representative VLA and WAM methods on RoboMME.
State-WAM achieves 53.75\% overall success, the highest
among the compared WAMs, surpassing RTP~\cite{liu2026rtp}
(48.63\%) by 5.12 percentage points.
State-WAM also outperforms memory-augmented VLA baselines
such as Mem4Act~\cite{zhang2026mem4act} and
FlowMem~\cite{shi2026flowmem}, despite differences in
their underlying policy architectures.
These results suggest that explicitly maintaining
evolving task information offers a promising complement
to visual memory for history-dependent WAM control.

\noindent\textbf{Performance across task suites.}
State-WAM achieves the highest success rates among the
compared WAMs on three of the four suites: Imitation
(68.50\%), Permanence (57.50\%), and Counting (49.67\%).
These suites involve distinct forms of historical
dependence.
Imitation requires retaining demonstrated behaviors
for subsequent execution, while Permanence involves
maintaining and revising object associations through
occlusions and scene changes.
Counting, in turn, requires accumulating task progress
across repeated interactions.
These results suggest that complementing visual memory
with persistent task-state representations can support
different forms of history-dependent manipulation tasks.

\begin{table}[htbp]
  \centering
\caption{
  Component ablations of State-WAM on RoboMME.
  Success rates (\%) are averaged over three inference
  noise seeds for each task suite.
  Avg. reports the overall mean $\pm$ standard
  deviation across seeds.
}
  \label{tab:rsr_ablation}
  \small
  \setlength{\tabcolsep}{1.0pt}
  \renewcommand{\arraystretch}{1.16}

  \begin{tabular*}{0.85\linewidth}{
    @{\extracolsep{\fill}}lccccc@{}
  }
    \toprule
    \textbf{Variant}
      & \textbf{Imit.}
      & \textbf{Perm.}
      & \textbf{Ref.}
      & \textbf{Cnt.}
      & \textbf{Avg.} \\
    \midrule

    Visual-Memory WAM
      & 59.33 & 47.33 & 32.17 & 27.50
      & \avgstat{41.58}{1.51} \\

    \midrule
    \multicolumn{6}{@{}l}{
      \textit{Persistent State Maintenance}
    } \\

    w/o Temporal Recurrence
      & 62.00 & 49.50 & 36.00 & 34.00
      & \avgstat{45.38}{0.88} \\

    Shared Recurrent Update
      & 65.00 & \textbf{58.00} & 39.00 & 44.17
      & \avgstat{51.54}{1.13} \\

    \midrule
    \multicolumn{6}{@{}l}{
      \textit{Structured State Supervision}
    } \\

    w/o Structured Supervision
      & 59.33 & 47.50 & 33.50 & 27.67
      & \avgstat{42.00}{1.27} \\

    w/o Progress Supervision
      & 59.33 & 54.17 & 38.83 & 28.83
      & \avgstat{45.29}{1.91} \\

    w/o Referential Supervision
      & 61.33 & 48.67 & 37.33 & 34.50
      & \avgstat{45.46}{1.75} \\

    \midrule
    \multicolumn{6}{@{}l}{
      \textit{State-Conditioned Action}
    } \\

    w/o State Modulator
      & 64.17 & 53.33 & 39.33 & 35.33
      & \avgstat{48.04}{1.65} \\

    Residual Cross-Attention
      & 63.33 & 55.33 & 39.17 & 38.50
      & \avgstat{49.08}{0.29} \\

    Video DiT Modulation
      & 62.83 & 51.33 & 37.67 & 37.17
      & \avgstat{47.25}{0.65} \\

    \midrule
    \textbf{Full State-WAM (Ours)}
      & \textbf{68.50}
      & 57.50
      & \textbf{39.33}
      & \textbf{49.67}
      & \avgstatbest{53.75}{0.45} \\

    \bottomrule
  \end{tabular*}
\end{table}

\subsection{Ablation Studies}
\label{sec:ablation}

\begin{figure*}[tp]
  \centering
  \includegraphics[width=\textwidth]{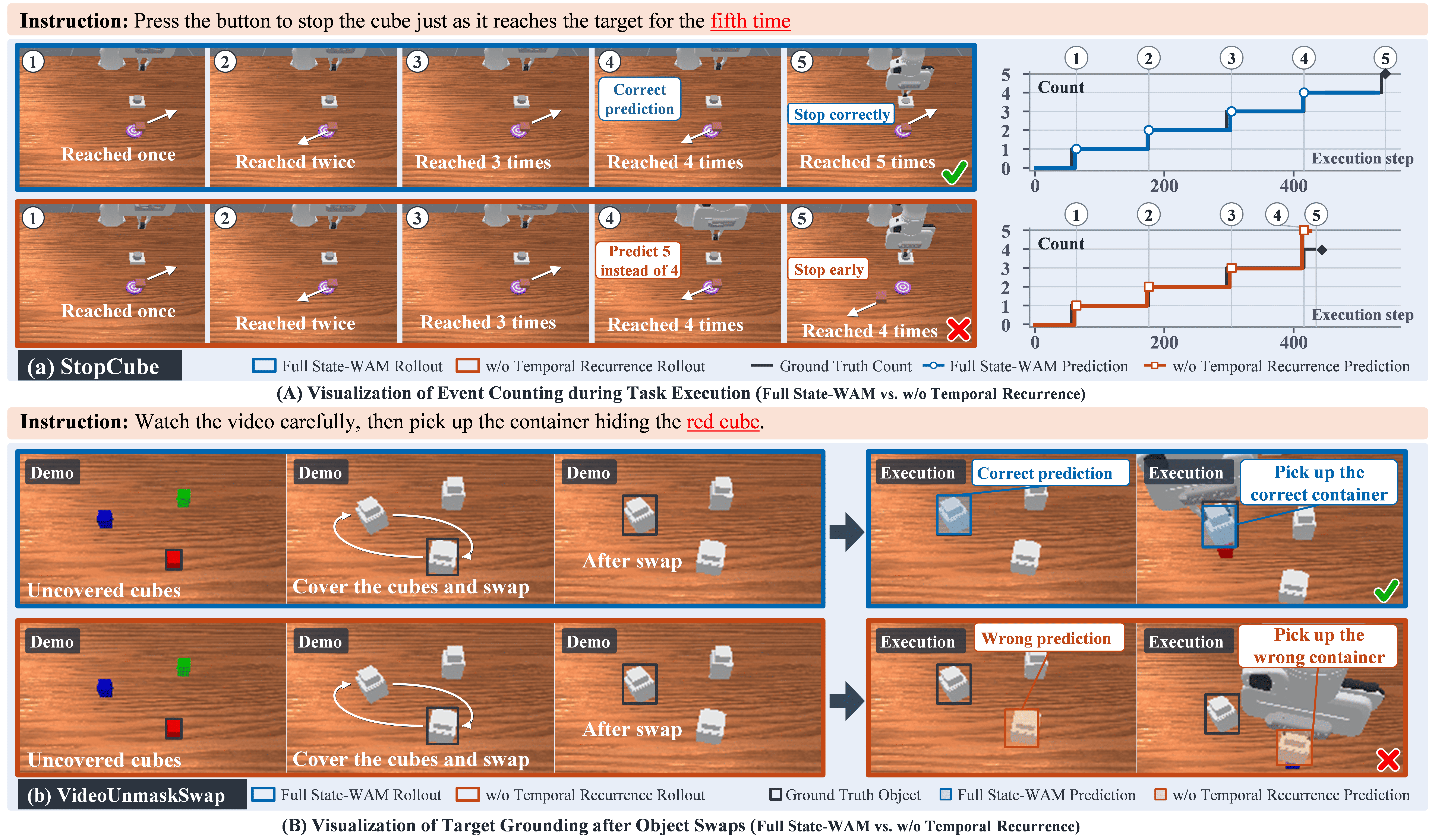}
  \caption{
    Qualitative comparison of Full State-WAM and its variant
    without temporal recurrence.
    (A) Event counting on StopCube.
    Black curves indicate ground-truth counts, while blue and
    orange curves show model predictions. Circled numbers link
    sampled frames to their corresponding execution steps.
    Full State-WAM stops at the fifth target visit, whereas the
    variant without temporal recurrence overcounts four visits
    as five and stops early.
    (B) Target grounding on VideoUnmaskSwap.
    The first three frames depict the demonstration,
where colored cubes are covered by containers
that are subsequently swapped.
The last two frames show execution.
    Full State-WAM correctly identifies and lifts the container
    hiding the red cube, whereas the variant without temporal
    recurrence selects and lifts an incorrect container.
Black boxes mark ground-truth referents, while blue and
    orange boxes denote the respective model predictions.
  }
  \label{fig:counting_exp}
\end{figure*}

\noindent\textbf{Ablation settings.}
Table~\ref{tab:rsr_ablation} examines three aspects of
State-WAM: persistent state maintenance, structured
state supervision, and state-conditioned action generation.
The \emph{Visual-Memory WAM} baseline retains the same
WAM backbone and visual KV cache but removes RSR
and the State Modulator.
For \emph{w/o Temporal Recurrence}, we reset the GRU
hidden states at each control request during both
training and inference, while retaining the remaining
architecture and supervision.
\emph{Shared Recurrent Update} shares GRU parameters
across progress and referential slots while preserving
independent hidden states.
For supervision ablations, we remove both auxiliary
objectives, only progress supervision, or only
referential supervision, respectively.
For action-conditioning ablations, we disable the
State Modulator, replace Action DiT AdaLN with gated
residual state cross-attention, or apply state modulation
to Video DiT instead of Action DiT.

\noindent\textbf{Does maintaining evolving task states improve control beyond visual memory?}
As shown in Table~\ref{tab:rsr_ablation},
State-WAM improves overall success from 41.58\%
for the Visual-Memory WAM baseline to 53.75\%.
Removing temporal recurrence reduces success to
45.38\%, despite retaining access to history-conditioned
visual features.
The largest degradation occurs on Counting
(49.67\% to 34.00\%), with substantial drops also
observed on Permanence (57.50\% to 49.50\%)
and Imitation (68.50\% to 62.00\%).
These results suggest that history-conditioned visual
evidence alone is less effective than explicitly
maintaining and updating task states across
control requests.
Sharing GRU parameters across progress and referential
states yields 51.54\% overall success, compared with
53.75\% using separate GRUs, suggesting a modest
benefit from type-specific recurrent updates.

\begin{figure}[htbp]
  \centering
  \includegraphics[width=0.72\linewidth]{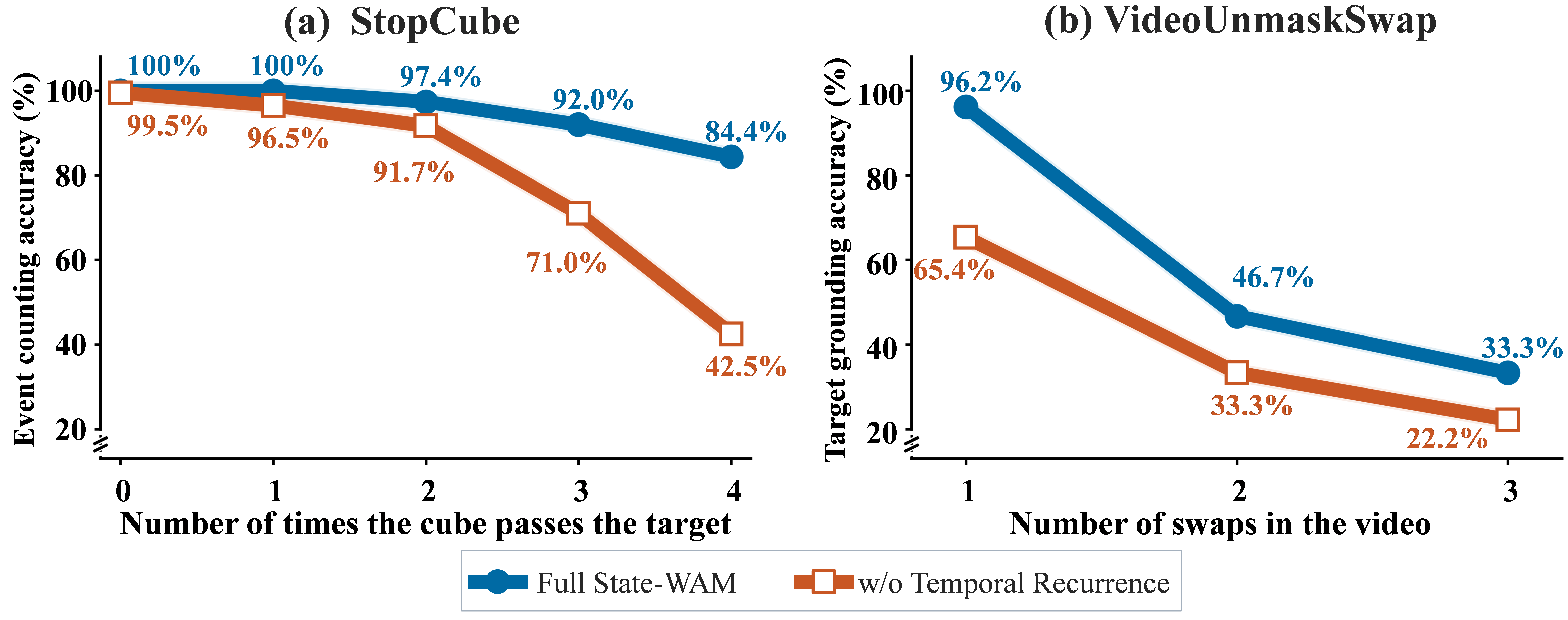}
\caption{
  Effect of temporal recurrence on task-state predictions,
  evaluated with three inference noise seeds.
  (a) StopCube: Exact count accuracy at each visit count,
  averaged equally across episodes using predictions
  before the next visit.
  (b) VideoUnmaskSwap: First-target grounding accuracy
  grouped by demonstration swap count.
  A prediction is correct if its IoU with the target
  container is $\geq 0.5$ and exceeds that with
  all distractors.
}

  \label{fig:temporal_recurrence}
\end{figure}

We further examine task-state predictions on two
representative tasks: StopCube for task progress
and VideoUnmaskSwap for referential context.
Figure~\ref{fig:counting_exp} illustrates how
State-WAM maintains accurate event counts and
target-container associations, while removing
temporal recurrence leads to incorrect predictions
and subsequent action failures.
Figure~\ref{fig:temporal_recurrence} provides quantitative
evidence: State-WAM achieves higher count accuracy
as target visits accumulate and more accurate
target grounding across increasing numbers of swaps.
Together, these analyses demonstrate that persistent
state updating improves the tracking of task progress
and historical referents, enabling more reliable
history-dependent action decisions.

\noindent\textbf{Does structured supervision improve task-state learning?}
As shown in Table~\ref{tab:rsr_ablation},
removing structured supervision reduces overall
success from 53.75\% to 42.00\%, approaching the
Visual-Memory WAM baseline (41.58\%).
Despite retaining the recurrent architecture and
State Modulator, action supervision alone does not
fully realize the benefits of persistent task states.
Removing progress or referential supervision
separately reduces overall success to 45.29\%
and 45.46\%, respectively.
In particular, removing progress supervision
substantially degrades Counting performance
(49.67\% to 28.83\%), consistent with its role
in tracking accumulated task progress.
Removing referential supervision reduces success on
Permanence (57.50\% to 48.67\%), highlighting its role in
maintaining instruction-relevant target associations
across interactions.
Together, these results highlight the importance
of structured supervision in learning task-relevant
recurrent states for action generation.

\begin{figure}[htbp]
  \centering
  \includegraphics[width=0.51\linewidth]{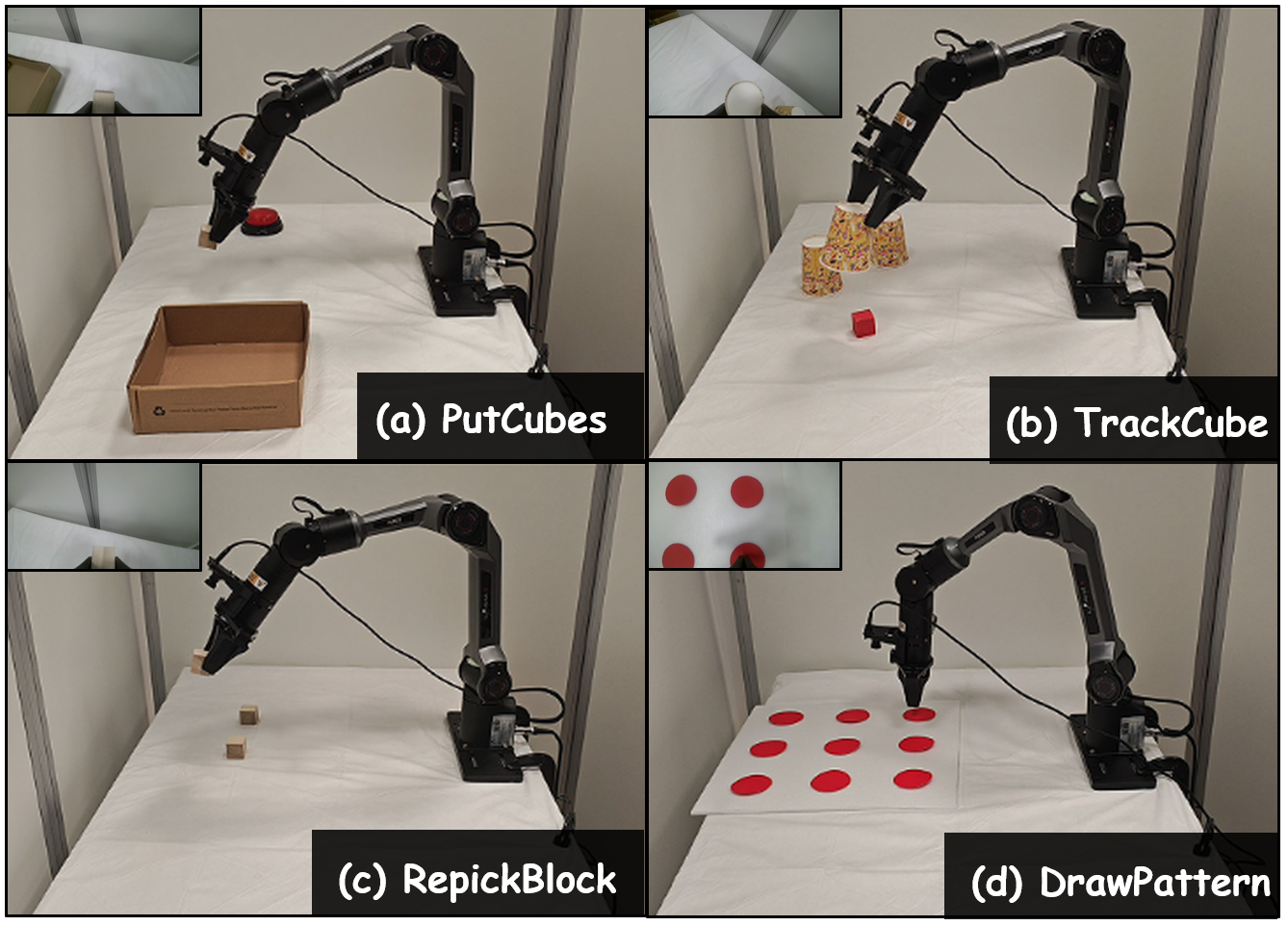}
  \caption{Real-world manipulation tasks on a Piper robot.}
  \label{fig:real_world}
\end{figure}

\noindent\textbf{How should persistent task states guide action generation?}
As shown in Table~\ref{tab:rsr_ablation},
removing the State Modulator reduces overall success
from 53.75\% to 48.04\%, with a pronounced drop
on Counting (49.67\% to 35.33\%).
This indicates the importance of directly incorporating
maintained task states into action generation.
The variant without state modulation still exceeds
the Visual-Memory WAM baseline (48.04\% vs.\
41.58\%), potentially benefiting from auxiliary
supervision of shared visual representations.
Replacing AdaLN modulation with gated residual
state cross-attention achieves 49.08\%, while
modulating the Video DiT instead of the Action DiT
yields 47.25\%.
These results suggest that action-conditioned AdaLN
provides a more effective interface for utilizing
persistent task states, complementing the original
visual conditioning of the WAM.

\subsection{Real-World Experiments}
\label{sec:real_world}

\begin{table}[htbp]
  \centering
  \caption{
    Real-world performance on four manipulation tasks.
    Each task entry reports successes out of 15 trials.
    Avg. is the unweighted mean success rate (\%).
  }
  \label{tab:rsr_real_world}
  \small
  \setlength{\tabcolsep}{3pt}
  \renewcommand{\arraystretch}{1.12}
  \resizebox{0.86\linewidth}{!}{%
    \begin{tabular}{@{}lccccc@{}}
      \toprule
      \textbf{Method}
        & \textbf{PutCubes}
        & \textbf{TrackCube}
        & \textbf{RepickBlock}
        & \textbf{DrawPattern}
        & \textbf{Avg.} \\
      \midrule
      $\pi_{0.5}$
        & 6/15 & 3/15 & 2/15 & 0/15 & 18.33 \\
      FrameSamp+Modul
        & \textbf{9/15} & 5/15 & 4/15 & 8/15 & 43.33 \\
      \midrule
      \textbf{State-WAM (Ours)}
        & \textbf{9/15} & \textbf{8/15} & \textbf{6/15} & \textbf{14/15} & \textbf{61.67} \\
      \bottomrule
    \end{tabular}%
  }
\end{table}

\noindent\textbf{Real-world setup and tasks.}
We evaluate State-WAM on four memory-dependent
manipulation tasks adapted from RoboMME~\cite{dai2026robomme},
using a Piper 6-DoF robotic arm with external and
wrist-mounted RGB cameras (Fig.~\ref{fig:real_world}).
The tasks cover distinct historical dependencies:
\emph{PutCubes} (Counting) requires placing a specified number of cubes into a bin before pressing the stop button;
\emph{TrackCube} (Permanence) requires maintaining
target identity through occlusion and cup movements;
\emph{RepickBlock} (Reference) requires recalling
a previously demonstrated target block; and
\emph{DrawPattern} (Imitation) requires reproducing
a demonstrated motion sequence.
The latter three tasks use pre-execution videos,
whereas PutCubes relies on interaction history
accumulated during execution.

\noindent\textbf{Real-world performance.}
We collect 700 teleoperated demonstrations: 100 for
PutCubes and 200 for each remaining task, with count
and bounding-box annotations providing structured
task-state supervision.
State-WAM, FrameSamp+Modul, and $\pi_{0.5}$ are trained
on the same dataset, with baselines following the
RoboMME training recipes~\cite{dai2026robomme}.
All models run on an NVIDIA RTX 6000 Ada GPU with
20\,Hz robot control.
As shown in Table~\ref{tab:rsr_real_world},
State-WAM achieves 61.67\% mean success over
15 trials per task, outperforming FrameSamp+Modul
(43.33\%) and $\pi_{0.5}$ (18.33\%).
The largest gains over FrameSamp+Modul occur on
DrawPattern (+40.0 percentage points) and
TrackCube (+20.0 percentage points).

\FloatBarrier
\section{Conclusion}
\label{sec:conclusion}

We have presented \textbf{State-WAM}, a world--action model that treats visual memory as evidence and complements it with persistent task-state reasoning.
Our key observation is that historical observations tell a policy what has happened, but acting correctly also requires knowing what that evidence implies for the task at hand.
State-WAM therefore maintains recurrent task states on top of visual memory, grounded in the instruction, shaped by structured supervision, and used directly to condition action generation.
Experiments in simulation and on a real robot show clear gains over memory-augmented baselines, and our ablations indicate that these gains rely on both recurrent updating and task-state supervision.
We hope that separating what a policy remembers from what it currently infers about the task will encourage WAMs that reason about evolving task
states rather than merely revisit the past.

\FloatBarrier
\clearpage
\maketitlesupplementary
\appendix
\renewcommand{\theHfigure}{supp.\arabic{figure}}
\renewcommand{\theHtable}{supp.\arabic{table}}

\setcounter{figure}{0}
\renewcommand{\thefigure}{S\arabic{figure}}
\setcounter{table}{0}
\renewcommand{\thetable}{S\arabic{table}}

\section{Implementation Details}
\label{sec:supp_impl}

\paragraph{Sampling the visual history}
We maintain a fixed visual context budget of up to 20 historical blocks, excluding the current observation. For tasks with a demonstration, the history consists of the recorded demonstration followed by the execution observations received so far. We exclude demonstration frames marked as unrecorded. The initial block of each phase contains a single observation, while subsequent blocks contain four observations sampled four frames apart. When the history contains at most 20 blocks, all blocks are retained. Otherwise, we retain the first two anchor blocks and the last four recent blocks, and uniformly sample 14 blocks from the intervening history. The selected blocks are arranged in chronological order.

\paragraph{Progress annotations}
We associate each count query with an event type, the phrase identifying
its referent, and the requested count. Its target at an execution frame is
the number of matching annotated completion frames up to and including
that frame. For example, if the fourth visit occurs at frame 48, a request
at frame 48 has target four. The increment target is the difference between
two consecutive valid counts for the same query. We omit that loss when
either count is unavailable or the query changes. One stage head uses a shared
vocabulary of 31 operations across all tasks. We map per-frame subgoal text
to these classes by rule. For example, \emph{static} and \emph{remain static}
both map to \texttt{wait}, while presses of the first and second buttons map
to distinct classes. We mask unrecognized labels. The training annotations contain count targets for the
four Counting tasks and VideoRepick (500 demonstrations in total).
All 16 tasks have stage annotations.

\paragraph{Referential annotations}
For RoboMME, we obtain object masks from simulator instance segmentation.
Task-specific rules bind the instructed referent to an instance ID using
the observed demonstration or reveal. For example, on VideoRepick the
demonstrated pickup identifies the block to select again. For wrist-view
labels, we replay the trajectory, match the recorded RGB observations, and
extract the same instance from the hand-camera segmentation. Supervision starts at the first frame where the binding is known.
A known target with no visible pixels supplies a negative visibility label. A missing
binding or an unannotated view supplies no label. For a visible target, we
convert the inclusive pixel bounds of its mask into a normalized box by taking
$(x_{\min},y_{\min},x_{\max}+1,y_{\max}+1)$ divided by the image width and
height along the respective axes.

The training annotations contain object bindings for all four Permanence
tasks and for VideoRepick, VideoPlaceButton, and VideoPlaceOrder
(700 demonstrations). Wrist-view annotations cover 1,148 frames
across 576 demonstrations, collected during approach or just before gripper
closure. We apply the wrist loss only at annotated requests. These masks
affect the auxiliary losses. Both recurrent state groups continue to update
on every task.

\paragraph{State modulation and recurrent training}
The recurrent states are updated before action denoising and used to modulate the FFN AdaLN of the Action DiT. For demonstration-conditioned tasks, recurrent states are updated sequentially during demonstration processing and carried into the execution phase without resetting. For a training window starting at request $t$, we replay requests
$1,\ldots,t-1$ from the same episode without gradient tracking to reconstruct
the recurrent states. We detach the resulting states at the window boundary. Up to four consecutive requests then share one
gradient graph. A window beginning at the first request uses the zero
initial state directly. Each independently sampled window reconstructs its
own prefix state, even when another window in the minibatch comes from the
same episode. Table~\ref{tab:supp_joint_hparams} summarizes the two training stages.

\begin{table}[htbp]
\centering
\caption{Training hyperparameters for State-WAM.}
\label{tab:supp_joint_hparams}
\small
\begin{tabular}{@{}lc@{}}
\toprule
\textbf{Parameter} & \textbf{Value} \\
\midrule
\multicolumn{2}{@{}l}{\textit{Stage 1. WAM backbone training}} \\
Optimization steps & 40,000 \\
Peak learning rate & $10^{-4}$ \\
\midrule
\multicolumn{2}{@{}l}{\textit{Stage 2. Joint training}} \\
Optimization steps & 40,000 \\
Effective batch size & 32 \\
Optimizer & AdamW \\
AdamW $(\beta_1,\beta_2)$ & $(0.9,0.95)$ \\
LR, Video DiT and Action DiT & $3\times10^{-5}$ \\
LR, Evidence Reader & $3\times10^{-5}$ \\
LR, other RSR modules and State Modulator & $10^{-4}$ \\
LR schedule & Cosine \\
Warm-up steps & 1,000 \\
Weight decay & 0 \\
Gradient clipping (max.\ norm) & 1.0 \\
\midrule
\multicolumn{2}{@{}l}{\textit{Loss weights in Eqs.~\eqref{eq:rsr_progress_loss}--\eqref{eq:rsr_total_loss}}} \\
Video and action flow weights, Eq.~\eqref{eq:wam_pretraining_loss} & $1,\;1$ \\
Progress group, $\lambda_p$ & $0.1$ \\
Count increment, $\lambda_{\Delta}$ & $0.5$ \\
Semantic stage, $\lambda_{\mathrm{stage}}$ & $1$ \\
Referential group, $\lambda_r$ & $1$ \\
Visibility, $\lambda_{\mathrm{vis}}$ & $0.1$ \\
Box $\ell_1$, $\lambda_{\mathrm{box}}$ & $1$ \\
Box GIoU, $\lambda_{\mathrm{giou}}$ & $0.05$ \\
\bottomrule
\end{tabular}
\par\smallskip
\begin{minipage}{0.62\linewidth}
\footnotesize
For each loss term in Eq.~\eqref{eq:rsr_referential_loss}, we compute the front-view and current
wrist-view means over their respective valid annotations, then add the
front-view mean and $0.25$ times the wrist-view mean.
\end{minipage}
\end{table}

\FloatBarrier
\section{Detailed RoboMME Benchmark Results}
\label{sec:supp_results}

\paragraph{Per-task success rates}
Table~\ref{tab:supp_task_means} expands every row of Table~\ref{tab:rsr_ablation} in the main
paper. For each variant, we evaluate the same checkpoint on a fixed set of
50 test episodes per task using inference noise seeds 0, 1, and~2.
Table~\ref{tab:supp_task_seeds} gives the individual seed results. For
each seed, the overall score is the unweighted mean of the 16 task rates.
We report the mean and sample standard deviation of these three scores.

\paragraph{Task-level differences}
Relative to Visual-Memory WAM, Full State-WAM gains 33.33 percentage
points on StopCube, 25.33 on SwingXtimes, and 24.00 on PickXtimes.
In the recurrence ablation, resetting the state at each request reduces
StopCube success from 59.33\% to 37.33\%.

On VideoRepick, which requires selecting a previously demonstrated block,
success rises from 24.67\% for Visual-Memory WAM to 28.00\% for Full
State-WAM. On RouteStick, Visual-Memory WAM already achieves 92.00\%, and
Full State-WAM achieves 88.00\%. The higher Imitation suite average thus
includes a four-point drop on this task.

\paragraph{Baseline results and evaluation protocol}
For Table~\ref{tab:robomme_main} of the main paper, we trained Fast-WAM and evaluated it and
State-WAM on the same 50 held-out episodes per task using three inference
noise seeds. The VLA and RTP scores come from the publications cited in
that table. For LingBot-VA, we averaged the per-task rates reported in
RTP for its time-aware variant. These published scores retain their
original training and evaluation protocols. Tables~\ref{tab:supp_task_means}
and~\ref{tab:supp_task_seeds} report our evaluations of all ten variants
under the fixed-episode protocol above.

\begin{table*}[tp]
\centering
\caption{Per-task success rates (\%) on RoboMME for all component ablations in Table~\ref{tab:rsr_ablation} of the main paper. Task entries are means over three inference noise seeds. Avg.\ gives the overall mean and its sample standard deviation across seeds. Bold indicates the highest mean in each column, including ties.}
\label{tab:supp_task_means}
\begingroup
\scriptsize\setlength{\tabcolsep}{2.0pt}
\renewcommand{\arraystretch}{1.0}
\resizebox{\textwidth}{!}{%
\begin{tabular}{@{}lccccccccccccccccc@{}}
\toprule
 & \multicolumn{4}{c}{\textbf{Counting}} & \multicolumn{4}{c}{\textbf{Permanence}} & \multicolumn{4}{c}{\textbf{Reference}} & \multicolumn{4}{c}{\textbf{Imitation}} &  \\
\cmidrule(lr){2-5} \cmidrule(lr){6-9} \cmidrule(lr){10-13} \cmidrule(lr){14-17}
\textbf{Method} & \shortstack{Bin\\Fill} & \shortstack{Pick\\Xtimes} & \shortstack{Swing\\Xtimes} & \shortstack{Stop\\Cube} & \shortstack{Video\\Unmask} & \shortstack{Button\\Unmask} & \shortstack{Video\\Unmask\\Swap} & \shortstack{Button\\Unmask\\Swap} & \shortstack{Pick\\Highlight} & \shortstack{Video\\Repick} & \shortstack{Video\\Place\\Button} & \shortstack{Video\\Place\\Order} & \shortstack{Move\\Cube} & \shortstack{Insert\\Peg} & \shortstack{Pattern\\Lock} & \shortstack{Route\\Stick} & \textbf{Avg.} \\
\midrule
Visual-Memory WAM & 17.33 & 48.00 & 18.67 & 26.00 & 78.00 & 69.33 & 26.00 & 16.00 & 60.67 & 24.67 & 28.00 & 15.33 & 57.33 & 10.67 & 77.33 & 92.00 & 41.58\,$\pm$\,1.51 \\
\midrule
\multicolumn{18}{@{}l}{\emph{Persistent State Maintenance}} \\
w/o Temporal Recurrence & 18.00 & 55.33 & 25.33 & 37.33 & 77.33 & 73.33 & 28.67 & 18.67 & 62.00 & 27.33 & 36.00 & 18.67 & 61.33 & 12.67 & 83.33 & 90.67 & 45.38\,$\pm$\,0.88 \\
Shared Recurrent Update & 20.67 & 60.00 & \textbf{45.33} & 50.67 & 80.67 & \textbf{85.33} & \textbf{39.33} & 26.67 & 68.67 & 24.00 & \textbf{44.00} & 19.33 & 60.67 & 19.33 & 91.33 & 88.67 & 51.54\,$\pm$\,1.13 \\
\midrule
\multicolumn{18}{@{}l}{\emph{Structured State Supervision}} \\
w/o Structured Supervision & 13.33 & 46.67 & 12.67 & 38.00 & 77.33 & 66.00 & 28.67 & 18.00 & 58.67 & 27.33 & 26.00 & 22.00 & 60.00 & 7.33 & 79.33 & 90.67 & 42.00\,$\pm$\,1.27 \\
w/o Progress Supervision & 18.00 & 50.00 & 16.67 & 30.67 & 81.33 & 76.00 & 36.00 & 23.33 & 60.00 & 30.00 & 42.67 & \textbf{22.67} & 54.67 & 10.00 & 87.33 & 85.33 & 45.29\,$\pm$\,1.91 \\
w/o Referential Supervision & 18.00 & 52.67 & 22.00 & 45.33 & 77.33 & 71.33 & 29.33 & 16.67 & 65.33 & 26.67 & 34.67 & \textbf{22.67} & 64.00 & 10.00 & 81.33 & 90.00 & 45.46\,$\pm$\,1.75 \\
\midrule
\multicolumn{18}{@{}l}{\emph{State-Conditioned Action}} \\
w/o State Modulator & \textbf{25.33} & 58.00 & 24.67 & 33.33 & 84.00 & 80.00 & 28.67 & 20.67 & \textbf{69.33} & 33.33 & 36.67 & 18.00 & 70.00 & 12.67 & 80.00 & \textbf{94.00} & 48.04\,$\pm$\,1.65 \\
Residual Cross-Attention & 23.33 & 60.00 & 30.00 & 40.67 & \textbf{88.00} & 77.33 & 26.67 & \textbf{29.33} & 66.00 & \textbf{34.67} & 34.67 & 21.33 & 67.33 & 11.33 & 82.67 & 92.00 & 49.08\,$\pm$\,0.29 \\
Video DiT Modulation & 21.33 & 61.33 & 24.00 & 42.00 & 83.33 & 79.33 & 23.33 & 19.33 & 63.33 & \textbf{34.67} & 33.33 & 19.33 & 66.00 & 12.67 & 79.33 & 93.33 & 47.25\,$\pm$\,0.65 \\
\midrule
Full State-WAM (Ours) & 23.33 & \textbf{72.00} & 44.00 & \textbf{59.33} & 84.00 & 83.33 & 34.00 & 28.67 & 68.00 & 28.00 & 39.33 & 22.00 & \textbf{72.67} & \textbf{20.67} & \textbf{92.67} & 88.00 & \textbf{53.75}\,$\pm$\,0.45 \\
\bottomrule
\end{tabular}}
\endgroup
\end{table*}

\begin{table*}[tp]
\centering
\caption{Success rates (\%) for individual inference noise seeds. Each task entry is twice the number of successful episodes out of 50. Avg.\ is the mean of the 16 task entries for that seed. Task columns follow Table~\ref{tab:supp_task_means}.}
\label{tab:supp_task_seeds}
\begingroup
\scriptsize\setlength{\tabcolsep}{2.0pt}
\renewcommand{\arraystretch}{1.0}
\resizebox{\textwidth}{!}{%
\begin{tabular}{@{}lcccccccccccccccccc@{}}
\toprule
 &  & \multicolumn{4}{c}{\textbf{Counting}} & \multicolumn{4}{c}{\textbf{Permanence}} & \multicolumn{4}{c}{\textbf{Reference}} & \multicolumn{4}{c}{\textbf{Imitation}} &  \\
\cmidrule(lr){3-6} \cmidrule(lr){7-10} \cmidrule(lr){11-14} \cmidrule(lr){15-18}
\textbf{Method} & \textbf{Seed} & \shortstack{Bin\\Fill} & \shortstack{Pick\\Xtimes} & \shortstack{Swing\\Xtimes} & \shortstack{Stop\\Cube} & \shortstack{Video\\Unmask} & \shortstack{Button\\Unmask} & \shortstack{Video\\Unmask\\Swap} & \shortstack{Button\\Unmask\\Swap} & \shortstack{Pick\\Highlight} & \shortstack{Video\\Repick} & \shortstack{Video\\Place\\Button} & \shortstack{Video\\Place\\Order} & \shortstack{Move\\Cube} & \shortstack{Insert\\Peg} & \shortstack{Pattern\\Lock} & \shortstack{Route\\Stick} & \textbf{Avg.} \\
\midrule
Visual-Memory WAM & 0 & 16 & 52 & 26 & 32 & 78 & 70 & 28 & 22 & 66 & 22 & 26 & 10 & 56 & 12 & 76 & 92 & 42.75 \\
 & 1 & 20 & 38 & 12 & 24 & 76 & 66 & 24 & 14 & 56 & 22 & 32 & 14 & 60 & 8 & 80 & 92 & 39.875 \\
 & 2 & 16 & 54 & 18 & 22 & 80 & 72 & 26 & 12 & 60 & 30 & 26 & 22 & 56 & 12 & 76 & 92 & 42.125 \\
\addlinespace[2pt]
w/o Temporal Recurrence & 0 & 18 & 52 & 28 & 36 & 76 & 80 & 26 & 18 & 60 & 30 & 40 & 16 & 58 & 14 & 84 & 90 & 45.375 \\
 & 1 & 20 & 56 & 22 & 38 & 74 & 72 & 32 & 18 & 56 & 26 & 36 & 18 & 56 & 14 & 84 & 90 & 44.5 \\
 & 2 & 16 & 58 & 26 & 38 & 82 & 68 & 28 & 20 & 70 & 26 & 32 & 22 & 70 & 10 & 82 & 92 & 46.25 \\
\addlinespace[2pt]
Shared Recurrent Update & 0 & 20 & 64 & 46 & 46 & 78 & 84 & 38 & 24 & 64 & 24 & 46 & 14 & 58 & 22 & 90 & 88 & 50.375 \\
 & 1 & 22 & 58 & 46 & 54 & 82 & 88 & 40 & 28 & 74 & 24 & 40 & 22 & 64 & 20 & 92 & 88 & 52.625 \\
 & 2 & 20 & 58 & 44 & 52 & 82 & 84 & 40 & 28 & 68 & 24 & 46 & 22 & 60 & 16 & 92 & 90 & 51.625 \\
\addlinespace[2pt]
w/o Structured Supervision & 0 & 14 & 56 & 10 & 36 & 82 & 64 & 30 & 20 & 58 & 30 & 26 & 24 & 60 & 10 & 80 & 90 & 43.125 \\
 & 1 & 12 & 44 & 20 & 46 & 76 & 68 & 30 & 18 & 58 & 26 & 22 & 20 & 58 & 6 & 80 & 92 & 42.25 \\
 & 2 & 14 & 40 & 8 & 32 & 74 & 66 & 26 & 16 & 60 & 26 & 30 & 22 & 62 & 6 & 78 & 90 & 40.625 \\
\addlinespace[2pt]
w/o Progress Supervision & 0 & 14 & 44 & 14 & 30 & 82 & 76 & 32 & 12 & 62 & 26 & 48 & 22 & 44 & 16 & 82 & 86 & 43.125 \\
 & 1 & 22 & 60 & 20 & 32 & 82 & 78 & 36 & 34 & 60 & 34 & 34 & 22 & 54 & 6 & 90 & 84 & 46.75 \\
 & 2 & 18 & 46 & 16 & 30 & 80 & 74 & 40 & 24 & 58 & 30 & 46 & 24 & 66 & 8 & 90 & 86 & 46 \\
\addlinespace[2pt]
w/o Referential Supervision & 0 & 12 & 50 & 22 & 40 & 78 & 72 & 28 & 16 & 62 & 24 & 30 & 18 & 60 & 12 & 82 & 90 & 43.5 \\
 & 1 & 20 & 52 & 24 & 50 & 74 & 74 & 32 & 22 & 70 & 28 & 36 & 24 & 64 & 10 & 80 & 90 & 46.875 \\
 & 2 & 22 & 56 & 20 & 46 & 80 & 68 & 28 & 12 & 64 & 28 & 38 & 26 & 68 & 8 & 82 & 90 & 46 \\
\addlinespace[2pt]
w/o State Modulator & 0 & 26 & 52 & 22 & 32 & 82 & 76 & 28 & 22 & 74 & 26 & 28 & 18 & 64 & 16 & 80 & 94 & 46.25 \\
 & 1 & 30 & 56 & 24 & 34 & 86 & 82 & 28 & 20 & 72 & 34 & 42 & 20 & 74 & 14 & 80 & 96 & 49.5 \\
 & 2 & 20 & 66 & 28 & 34 & 84 & 82 & 30 & 20 & 62 & 40 & 40 & 16 & 72 & 8 & 80 & 92 & 48.375 \\
\addlinespace[2pt]
Residual Cross-Attention & 0 & 26 & 58 & 26 & 42 & 90 & 78 & 26 & 32 & 66 & 30 & 36 & 24 & 68 & 10 & 84 & 92 & 49.25 \\
 & 1 & 22 & 58 & 28 & 40 & 88 & 80 & 26 & 30 & 70 & 40 & 34 & 20 & 66 & 10 & 84 & 92 & 49.25 \\
 & 2 & 22 & 64 & 36 & 40 & 86 & 74 & 28 & 26 & 62 & 34 & 34 & 20 & 68 & 14 & 80 & 92 & 48.75 \\
\addlinespace[2pt]
Video DiT Modulation & 0 & 22 & 60 & 30 & 48 & 86 & 80 & 24 & 20 & 60 & 34 & 34 & 20 & 60 & 10 & 80 & 94 & 47.625 \\
 & 1 & 26 & 60 & 22 & 42 & 80 & 80 & 22 & 20 & 66 & 36 & 30 & 18 & 62 & 8 & 80 & 92 & 46.5 \\
 & 2 & 16 & 64 & 20 & 36 & 84 & 78 & 24 & 18 & 64 & 34 & 36 & 20 & 76 & 20 & 78 & 94 & 47.625 \\
\addlinespace[2pt]
Full State-WAM (Ours) & 0 & 28 & 70 & 44 & 56 & 86 & 84 & 36 & 26 & 68 & 28 & 36 & 26 & 70 & 26 & 92 & 86 & 53.875 \\
 & 1 & 22 & 74 & 46 & 60 & 82 & 82 & 30 & 32 & 68 & 28 & 36 & 22 & 70 & 18 & 92 & 90 & 53.25 \\
 & 2 & 20 & 72 & 42 & 62 & 84 & 84 & 36 & 28 & 68 & 28 & 46 & 18 & 78 & 18 & 94 & 88 & 54.125 \\
\bottomrule
\end{tabular}}
\endgroup
\end{table*}

\FloatBarrier
\section{Additional Qualitative Results}
\label{sec:supp_qualitative}

\begin{figure*}[t]
\centering
\includegraphics[width=\textwidth]{sec/figs/fig_big_count_object.png}
\caption{Qualitative comparison of Full State-WAM and its variant without temporal recurrence. (A) Event counting during task execution. Numbered frames correspond to steps along each count trajectory. (B) Referential grounding after changes in object positions.}
\label{fig:supp_qualitative_rollouts}
\end{figure*}

Figure~\ref{fig:supp_qualitative_rollouts} extends Fig.~\ref{fig:counting_exp} of the main paper with three additional counting tasks
and three additional grounding tasks. In each example, the blue and orange
rows show separate closed-loop rollouts of Full State-WAM and the variant
without temporal recurrence, respectively.

\paragraph{Tracking completed events}
In Fig.~\ref{fig:supp_qualitative_rollouts}(A), the black curve gives the
ground-truth count for each policy's own rollout.
On PickXtimes, the variant without recurrence completes the third placement
but its predicted count stays at two. On SwingXtimes, it makes the opposite
error: its count reaches three after only one complete back-and-forth motion.
Full State-WAM reaches three in both examples, in agreement with the final
ground-truth counts. BinFill illustrates a different failure: the ablated
model's predicted count drops from two to one even though the number of
completed placements cannot decrease.

\paragraph{Grounding historical referents}
Figure~\ref{fig:supp_qualitative_rollouts}(B) shows how earlier observations
identify a target after objects have moved. In ButtonUnmaskSwap, the instruction identifies the container by the green
cube it covered before the swap. In VideoRepick, the demonstrated pickup
distinguishes one green block from the others. In VideoPlaceButton, the
button press identifies which earlier placement matters: the robot must
recover the target used immediately before the press. In the last two execution frames, the full model's predicted boxes follow the
instructed referents in these examples, while the variant without
recurrence localizes a different container, block, or placement target.

\FloatBarrier
\section{Real-World Experimental Details}
\label{sec:supp_real_world}

\paragraph{Robot Setup and Data Collection}
We use an SO101 leader arm to teleoperate the Piper robot.
Each recording contains front-view and wrist-view RGB images,
measured robot states, and commanded actions. Images are
recorded at $640 \times 480$ and resized to $224 \times 224$
per view for policy input. Both proprioception and recorded
actions are seven-dimensional: six joint positions in radians
and the gripper opening in meters. Recorded actions specify
absolute position targets, while measured states provide
feedback on the robot's actual configuration. For WAM training, joint targets are converted to
displacements relative to the measured joint configuration
at the beginning of each action chunk.
All joint targets within a chunk share this reference,
while gripper targets remain absolute.

We follow the progress and referential target definitions
used in simulation, with supervision determined by
the annotations available for each real-world task.
For PutCubes, count labels indicate the number of
completed cube transfers at each annotated observation.
For TrackCube and RepickBlock, target visibility and
bounding-box annotations identify the task-relevant
referent and its location in the annotated camera view.
The referent is determined by the instruction and
the reference demonstration.
DrawPattern uses paired reference videos and execution
trajectories without additional count, visibility,
or bounding-box supervision. Semantic stage annotations are derived from recorded trajectories using the same operation vocabulary and stage supervision as in simulation.
Auxiliary losses are computed only for valid annotated
targets and views; missing annotations are masked out.

\paragraph{Training configuration}
We follow the two-stage training procedure and
stage-specific optimization settings used in simulation
(Table~\ref{tab:supp_joint_hparams}).
For real-world experiments, we reduce the training
updates from 40,000 to 30,000 per stage.
Stage~1 trains the WAM backbone, while Stage~2 jointly
optimizes the backbone, RSR, and State Modulator.
We retain the stage-specific learning rates, optimizer
settings, learning-rate scheduling rules, and loss weights.
Auxiliary losses are computed only where the corresponding
annotations are available.
FrameSamp+Modul and $\pi_{0.5}$ follow their respective
training configurations described in
RoboMME~\cite{dai2026robomme}, except that both are trained for 60,000 optimization steps to match the total number of training updates of State-WAM.

\paragraph{Deployment and evaluation}
State-WAM predicts 16-step action chunks, while FrameSamp+Modul and $\pi_{0.5}$ predict 20-step chunks. All methods execute 16 actions per request at 20 Hz and are evaluated on the same 15 held-out configurations per task. Test reference videos are excluded from training. Success is judged manually based on correct task completion within 1,200 executed action steps.

\end{document}